\documentclass[conference]{IEEEtran}
\IEEEoverridecommandlockouts
\usepackage{cite}
\usepackage{amsmath,amssymb,amsfonts}
\usepackage{algorithmic}
\usepackage{graphicx}
\usepackage{textcomp}
\usepackage{subcaption}
\usepackage{xcolor}
\usepackage{booktabs}
\usepackage{url}
\def\BibTeX{{\rm B\kern-.05em{\sc i\kern-.025em b}\kern-.08em
    T\kern-.1667em\lower.7ex\hbox{E}\kern-.125emX}}
\begin{document}

\title{Robust Federated Learning under  Byzantine Attacks in Automotive Semantic Segmentation\\
}

\author{
	\IEEEauthorblockN{Emmanouil Kritharakis\IEEEauthorrefmark{1}, Antonios Makris\IEEEauthorrefmark{1}, Alexandros Gkillas\IEEEauthorrefmark{2}, Aris S. Lalos\IEEEauthorrefmark{2}, \\ Dusan Jakovetic\IEEEauthorrefmark{3}, Konstantinos Tserpes\IEEEauthorrefmark{1}}
\IEEEauthorblockA{\IEEEauthorrefmark{1}\textit{School of Electrical and Computer Engineering}, 
\textit{National Technical University of Athens}, 
Athens, Greece  \\
\{ekritharakis, antoniosmakris, tserpes\}@mail.ntua.gr}
\IEEEauthorblockA{\IEEEauthorrefmark{2}\textit{Industrial Systems Institute}, 
	\textit{Athena Research Center}, 
	Patras Science Park, Greece \\
	\{gillas, lalos\}@athenarc.gr}
\IEEEauthorblockA{\IEEEauthorrefmark{3}\textit{Department of Mathematics and Informatics}, 
	\textit{Faculty of Sciences, University of Novi Sad}, 
	Novi Sad, Serbia \\
	dusan.jakovetic@dmi.uns.ac.rs}
}

\maketitle

\begin{abstract}
Federated Learning enables collaborative model training without centralizing raw private data.  However, it remains vulnerable to Byzantine attacks that can corrupt local datasets or manipulate model updates. This work investigates the robustness of various defense mechanisms in the context of cooperative LiDAR semantic segmentation against a diverse suite of data- and model-poisoning attacks, including semantic label-flipping, sign-flipping, Gaussian noise, A Little Is Enough, and Inner Product Manipulation. To validate these defenses, we design a heterogeneous, Flower-based simulation environment utilizing the automotive-specific SemanticPOSS dataset. We partition distinct driving routes among the participating vehicles (acting as FL clients) as local training sets, while sensor-level heterogeneity is modeled by applying observational filters that restrict the sensor's field of view or obscure specific semantic object classes. Experimental results demonstrate that among the evaluated defense strategies, FedGreed mechanism exhibits superior robustness, consistently maintaining high centralized evaluation accuracy across all adversarial scenarios compared to alternative state-of-the-art defense mechanisms.
\end{abstract}


\section{Introduction}
\label{introduction}

Federated Learning (FL) is a distributed machine learning (ML) paradigm that enables multiple clients to collaboratively train a shared model without exchanging their local datasets \cite{mcmahan2017communication}. Instead of transferring raw data to a central server, clients perform training locally and communicate only model parameters or updates, which are then aggregated to construct an improved global model \cite{khan2021federated}. This process is typically coordinated by a central server, which distributes the current global model to the participating clients, receives their locally trained updates, and applies an aggregation rule to generate the model for the next communication round. By keeping data decentralized, FL is particularly suitable for applications where data is sensitive, geographically distributed, or subject to strict privacy constraints. At the same time, FL can reduce communication overhead compared with traditional centralized or distributed learning approaches, since multiple local optimization steps can be performed before model updates are transmitted \cite{arjevani2015communication,konevcny2016federated}. 

Beyond its general applicability, FL has been increasingly explored in several real-world domains, including mobile services, healthcare, finance, IoT environments, and intelligent transportation systems \cite{papadopoulos2024recent, alsharif2024contemporary}. In the automotive domain \cite{fantauzzo2022feddrive,fani2023feddrivev2}, FL is particularly relevant for connected autonomous vehicles (CAVs) \cite{chellapandi2024survey}, which generate large volumes of heterogeneous data from perception sensors, electronic control units and vehicle-to-everything (V2X) communications \cite{chellapandi2023federated}. Such data, including camera, radar, and LiDAR measurements, may be distributed across different vehicles, fleets, roadside infrastructures, or cloud platforms, making centralized data collection computationally costly and privacy-sensitive. 

Nevertheless, the decentralized nature of FL introduces new attack surfaces, as the server has limited visibility into clients' local data and training processes. Among the most critical security threats are poisoning attacks, where adversaries intentionally corrupt local data or manipulate model updates in order to degrade the performance of the global model or steer its predictions toward malicious objectives \cite{baruch2019little,xie2020fall}. More specifically, depending on which part of the client's information is poisoned, poisoning attacks are classified into two main types: data poisoning and model poisoning.
In data poisoning attacks, the adversary is assumed to have access to the local training data of one or more participating clients and the ability to manipulate it \cite{tolpegin2020data}. Since data resides locally on client devices, a malicious participant can compromise the training process by altering its own dataset before local model training \cite{wang2022defense}.
Model poisoning attacks refer to scenarios in which an adversary manipulates local model updates before they are transmitted to the server, or embeds hidden backdoors into the global model \cite{bagdasaryan2020backdoor,bhagoji2019analyzing}. Such attacks can severely compromise the reliability of FL systems by degrading the accuracy of the aggregated model and potentially leading to erroneous or misleading predictions \cite{yazdinejad2024robust}.

Numerous defense strategies have been proposed to mitigate poisoning attacks in FL and improve the resilience of distributed training against malicious clients. These defenses aim to preserve the integrity of the global model despite adversarial behavior during local training or model update submission. In recent years, several Byzantine-resilient approaches have been introduced to protect collaborative optimization and maintain model performance in the presence of corrupted participants \cite{rodriguez2023survey}. Among these defenses, robust aggregation rules represent one of the most widely adopted approaches. Instead of relying on the conventional arithmetic mean as employed in the FedAvg algorithm \cite{mcmahan2017communication}, which is highly sensitive to outliers and can be significantly affected even by a small number of malicious updates, robust aggregators attempt to estimate a reliable global update from a potentially compromised set of client updates. Typical approaches include geometric median \cite{chen2017distributed}, Multi-Krum \cite{blanchard2017machine}, coordinate-wise median \cite{yin2018byzantine}, and trimmed mean \cite{yin2018byzantine}. However, the continuous development of more advanced attack strategies, such as A Little Is Enough (ALIE) \cite{baruch2019little} and Inner Product Manipulation (IPM) \cite{xie2020fall}, has shown that robust aggregation remains challenging, particularly under realistic non-independent and identically distributed (non-IID) data distributions where benign client updates may naturally exhibit high variability \cite{li2023experimental}. Thus, defending against adversarial attacks remains an open issue in FL.

In this work, we evaluate the robustness of several aggregation-based defence mechanisms under adversarial conditions. The evaluated methods include our previously proposed FedGreed \cite{kritharakis2025fedgreed} and Loss-based Clustering \cite{kritharakis2025robust}, as well as other state-of-the-art aggregation mechanisms. These include standard aggregation baselines such as Mean, and Multi-Krum, as well as more sophisticated approaches such as Robust Federated Aggregation (RFA) \cite{pillutla2022robust}, FoolsGold \cite{fung2020limitations}, and FL-Defender \cite{jebreel2023fl}. The evaluation is conducted under a diverse set of adversarial settings, ranging from semantic label flipping, sign flipping, and Gaussian noise attacks to more advanced attacks such as ALIE and IPM.
While FedGreed and Loss-based Clustering have previously been evaluated on conventional benchmark datasets, such as MNIST, Fashion-MNIST, and CIFAR-10, these settings do not fully capture the complexity of real-world FL scenarios in safety-critical domains. In particular, automotive 3D semantic segmentation involves high-dimensional sensor data, semantic scene understanding, class imbalance, and strong data heterogeneity across clients.  Therefore, this work extends the evaluation of FedGreed and Loss-based Clustering to a more realistic automotive-specific setting by utilizing SemanticPOSS, a LiDAR point-cloud semantic segmentation dataset.
To assess robustness under realistic FL conditions, our evaluation employs highly non-IID data partitions coupled with adversarial ratio equal to $50\%$. The heterogeneity of the data partitioning is established through a dual approach: distributing unique segments of the automotive dataset's training routes among the participants, and simultaneously applying participant-specific observational filters (as described in Section~$\ref{experiments}$). The experimental simulations are implemented using the Flower framework\footnote{https://flower.ai/}, involving $20$ clients collaboratively training a model on the aforementioned automotive-specific dataset.
Our experimental results demonstrate that the proposed methods consistently outperform existing baselines in terms of centralized accuracy and convergence robustness, even under ongoing attack scenarios where the number of malicious clients is not known a priori. This indicates strong resilience and adaptability under adversarial conditions. 


The remainder of the paper is organized as follows. Section \ref{related_work} reviews related work on federated perception in CAVs and Byzantine-tolerant security mechanisms. Section \ref{threat_and_defences} presents the adversarial threat models and defence mechanisms considered and evaluated in this study. Section \ref{experiments} describes the experimental setup and reports the experimental results. Finally, Section \ref{conclusion} concludes with key insights and outlines directions for future
work.

\section{Related Work}
\label{related_work}

Federated Learning has been increasingly investigated in CAVs as a means of exploiting distributed sensor data without
centralizing the raw observations \cite{chellapandi2024survey}. In automotive
perception, FedDrive introduced a federated semantic-segmentation benchmark
that accounts for client-level domain shift and statistical heterogeneity,
while FedDrive~v2 extended this analysis to label-distribution skewness
\cite{fantauzzo2022feddrive,fani2023feddrivev2}. FedSeg considered semantic
segmentation when clients possess different subsets of semantic classes
\cite{miao2023fedseg}. For three-dimensional perception, FL has been applied
to LiDAR panoptic segmentation through the PCF-Net architecture
\cite{shi2022federated}, whereas in \cite{10314010}, the authors considered federated LiDAR super-resolution using measurements obtained under different automotive
environments. Federated perception has also been
extended to multi-vehicle bird's-eye-view representations through FedBEVT
\cite{song2024fedbevt}. Collectively, these studies address privacy-preserving
collaboration, domain and label shift, sensor heterogeneity, and model
generalization in automotive perception.

The integrity of federated automotive models can nevertheless be compromised
by malicious participants. A bandit-based black-box
data-poisoning attack against federated autonomous-driving models has been proposed in \cite{wang2023bandit}. FLStealth and the
targeted Off-Track Attack were introduced for federated vehicle-trajectory prediction. Their evaluation showed that commonly used server-side defenses may provide limited protection against targeted regression attacks \cite{garg2024poisoning}. Most
directly related to robust aggregation, 
Byzantine-resilient aggregators have been benchmarked against untargeted model-poisoning attacks
using autonomous-vehicle and general-purpose datasets under IID, non-IID, and
imbalanced distributions, as well as cross-device and cross-silo settings
\cite{almutairi2024benchmark}.
Several automotive-specific defenses have also been proposed. Multimodal fusion, gradient compression, and robust aggregation have been combined for
Byzantine-resilient intelligent-vehicle perception \cite{wu2024byzantine}.
DOTFL uses optimal-transport-based clustering and outlier detection to discard
suspicious vehicular model contributions before distributed aggregation
\cite{pacheco2024distributed}. Malicious-update has also been
incorporated into personalized FL for autonomous driving \cite{fu2024secure},
whereas DRL-PBFL combines reinforcement-learning-based aggregation with secure
aggregation to address Byzantine vehicles and an honest-but-curious edge
server \cite{pan2025privacy}. Blockchain, homomorphic encryption, filtering,
and update clipping have also been combined to mitigate label-flipping and
model-manipulation attacks in Internet-of-Vehicles environments
\cite{ullah2025blockchain}. The present evaluation complements this literature
by focusing on LiDAR semantic segmentation on SemanticPOSS and by examining
representative aggregation mechanisms under heterogeneous client partitions
and multiple Byzantine attack models.

\section{Threat Models and Defense Mechanisms}
\label{threat_and_defences}

This section presents the adversarial threat models and aggregation-based defence mechanisms considered in our evaluation. We first introduce the poisoning attacks used to compromise the FL process, covering both data-level and model-level attacks, and then describe the aggregation strategies evaluated, including standard baselines, Byzantine-resilient aggregation rules, and more advanced defence frameworks.

\subsection{Threat models}
\label{threat_models}

\textbf{Semantic Label flipping} \cite{achara2026right}: In label-flipping attacks \cite{guo2021siren, tolpegin2020data}, malicious clients alter their local training data by mislabeling class labels prior to local model training. Unlike standard label-flipping attacks, semantic label flipping performs semantic cross-category substitutions. Specifically, labels are mapped to classes with substantially different semantic meanings, forcing the local model to learn misleading associations between visual patterns and semantic classes. In this work, the attack is organized into four different semantic categories depending on the malicious client, including vehicle-related, human-related, ground-related, and structure-related transformations, as discussed in Section~$\ref{experiments}$. The impact of this attack is amplified by the deliberate selection of semantically distant label substitutions, which introduce systematic and interpretable inconsistencies into the local training data. For instance, an object originally annotated as a \textit{bike} is reassigned to the \textit{plants} category, rather than a semantically related class such as \textit{rider}.

\textbf{Sign Flipping} \cite{guo2021siren,li2023experimental}: The adversary aims to maximize the loss via gradient ascent instead of gradient descent. In particular, the adversary disrupts
training by flipping the signs of model updates, thereby impairing the convergence of the global model.

\textbf{Gaussian Noise Attack}  \cite{fang2020local,li2023experimental}: In this form of Byzantine attack, malicious clients perturb their local model updates by introducing random noise prior to server-side aggregation. After local training, a malicious client adds Gaussian noise directly to each model parameter. Let \( \theta_k^t \) denote the local model parameters of malicious client \( k \) at communication round \( t \). For each parameter coordinate \( i \), the perturbed model submitted to the server is given by:
\[
\tilde{\theta}_{k,i}^t = \theta_{k,i}^t + \epsilon_i,
\qquad
\epsilon_i \sim \mathcal{N}(\mu, \sigma^2).
\]
Here, \( \epsilon_i \) denotes the Gaussian noise added to the \( i \)-th parameter, \( \mu \) denotes the configured noise mean, and \( \sigma \) denotes the configured noise standard deviation. By injecting such perturbations into the local model weights, malicious clients aim to distort the aggregated global update, degrade convergence, and reduce the final performance of the global model.  In this work, the injected noise is
sampled from a distribution with a mean of $\mu = 0$ and a
fixed variance of $\sigma^2 = 0.1$.

\textbf{ALIE} \cite{baruch2019little}: A Little Is Enough is a more sophisticated variant of noise-based attacks, as the choice of the noise introduced becomes bound to a range for each coordinate based on benign clients. 
Rather than relying on large parameter deviations, ALIE shows that carefully crafted small perturbations of a few clients are sufficient to undermine convergence performance and bypass defense schemes. The attack assumes that client model parameters are IID and follow a normal distribution. By exploiting the empirical variance of benign updates, ALIE constrains the malicious perturbations to remain within a statistically plausible range, thereby increasing their stealthiness. Therefore, it can mislead the median of overall weight updates, a key metric for some defenses’ mitigation or detection, ensuring the negative impact is less likely to be eliminated.
More specifically, for each coordinate \( i \in [d] \), the attackers calculate the mean \( \mu_i \) and standard deviation \( \delta_i \) over the benign updates and set malicious updates to values in the range \( (\mu_i - z^{\max}\delta_i, \mu_i + z^{\max}\delta_i) \), where \( z^{\max} \) ranges from 0 to 1 and is typically obtained from the cumulative standard normal function. In this work, we set the $z_{max}$ equal to $1$. The \(i\)-th malicious update is then obtained as
\(\Delta^{t}_{k,i} \leftarrow \mu_i - z^{\max}\mu_i .\)

\textbf{IPM} \cite{xie2020fall}: Inner Product Manipulation targets the convergence condition of stochastic gradient descent. For convergence, the inner product between the benign gradient $\bar{g}$ and the robust estimator's output must be positive to ensure steady loss minimization. IPM violates this condition by forcing the aggregated update in the opposite direction, yielding a negative inner product that degrades convergence. Although the most direct attack strategy is to invert the sign of the benign gradient, fully sign-inverted updates are easily detected by distance-to-median robust aggregators. To maintain stealth, IPM introduces a positive scaling coefficient to control the magnitude of the malicious gradients. Assuming the attacker knows the mean of benign updates, malicious clients submit scaled, sign-inverted updates to systematically obstruct training. Furthermore, as the benign gradient approaches zero late in training, the accumulated effect of these scaled adversarial updates continues to invalidate the positive-alignment condition.

\subsection{Defence Mechanisms}
\label{defences}

\textbf{FedGreed} \cite{kritharakis2025fedgreed}: FedGreed is a robust aggregation strategy designed to mitigate Byzantine attacks by leveraging a small, server-side validation dataset. Specifically, the central server evaluates each client's proposed model update against this dataset to compute its corresponding inference loss. The updates are then sorted in ascending order based on these loss values. FedGreed employs a greedy approach, progressively aggregating the model updates with the lowest losses until incorporating the next candidate model update yields no further improvement in the overall validation loss. The final aggregated model from this selected subset subsequently serves as the global model for the upcoming FL round.

\textbf{Loss-based Clustering} \cite{kritharakis2025robust}: While FedGreed relies on sequential loss improvement, Loss-based Clustering offers a clustering-based alternative that utilizes the exact same server-held test set paradigm. Following the extraction of the clients' inference losses, Loss-based Clustering processes these values using $K$-Means clustering to autonomously separate the updates into two distinct groups. The subset characterized by the lower mean loss is designated as the trustworthy cluster. The global model for the ensuing round is then computed strictly by aggregating the updates from this honest partition, effectively rejecting all malicious updates before formulating the global model for the subsequent iteration.

\textbf{Mean} \cite{mcmahan2017communication}: Serves as the standard aggregation rule in FL, commonly referred to as FedAvg. The central server computes a coordinate-wise average of client updates, weighted proportionally to each client's local dataset size to reflect the underlying data distribution. While computationally efficient and widely adopted under honest, IID assumptions, FedAvg is highly vulnerable to adversarial inputs. Because it lacks inherent robustness guarantees and remains highly sensitive to outliers, even a single malicious client can significantly bias the global model \cite{lu2024federated, tang2022fedcor}. 
 
\textbf{Multi-Krum} \cite{blanchard2017machine}: A Byzantine-robust aggregator, Multi-Krum evaluates client updates by assessing their relative consistency. For each update, the server computes a score based on the sum of squared Euclidean distances to its $N-f-2$ nearest neighbors, where $N$ is the total client count and $f$ is the assumed upper bound of malicious actors. Lower scores indicate stronger alignment with the majority. Multi-Krum selects a subset of $k$ updates (where $k \leq N - f - 2$) with the lowest scores and aggregates them via coordinate-wise averaging. This filters out outliers, safeguarding the model against poisoning while achieving greater convergence stability than single-update selection. However, its efficacy remains strictly dependent on prior, accurate knowledge of the malicious upper bound $f$.

\textbf{RFA} \cite{pillutla2022robust}: RFA is designed to improve the statistical robustness by minimizing the sum of Euclidean distance between the aggregated model and the client updates. This method relies on the geometric median, which is computed efficiently using a Weiszfeld-type algorithm, to reduce the influence of contaminated updates under the assumption that malicious updates significantly deviate from benign ones. RFA is agnostic to the level of corruption and aggregates model updates without requiring access to each device's individual data contribution. Although RFA is computationally more expensive than standard averaging-based aggregation methods, its geometric resilience makes it particularly effective in heterogeneous or unreliable FL settings.

\textbf{FL-Defender} \cite{jebreel2023fl}: Designed to counteract targeted poisoning attacks in FL, FL-Defender exploits the discriminative behavior of last-layer gradients. Specifically, it extracts these gradients from local updates and computes pairwise cosine similarities to capture directional differences among clients. To reduce redundancy, Principal Component Analysis (PCA) compresses the resulting similarity matrix. FL-Defender then aggregates these features into a centroid and tracks each client's deviation from it across training rounds. Clients with significant deviations are assigned lower long-term trust scores, reducing their aggregation weights. This suppresses malicious contributions and preserves global model performance while maintaining low server-side computational overhead.

\textbf{FoolsGold} \cite{fung2020limitations}: Designed to mitigate Sybil attacks in FL, FoolsGold exploits the observation that colluding clients often submit highly similar model updates over time to collectively bias the global model. To detect collusion, it computes pairwise cosine similarity over historical client-update vectors. Clients exhibiting unusually high mutual similarity are assigned lower trust scores. These scores are normalized by the maximum observed trust and refined via a logit transformation to sharpen discrimination. The global model is then aggregated using these final trust weights, minimizing the influence of low-trust Sybils without requiring prior knowledge of the attacker count. However, FoolsGold assumes malicious updates are consistently more aligned than benign ones. In heterogeneous, non-IID FL settings, honest clients may produce seemingly similar updates, leading to false positives and incorrect penalties. Furthermore, adaptive adversaries can evade detection by introducing diversity into their updates to bypass the angular similarity check.

\section{Experiments}
\label{experiments}

\begin{figure*}[t]
    \centering
    \begin{subfigure}[b]{0.48\textwidth}
        \centering
        \includegraphics[width=\linewidth]{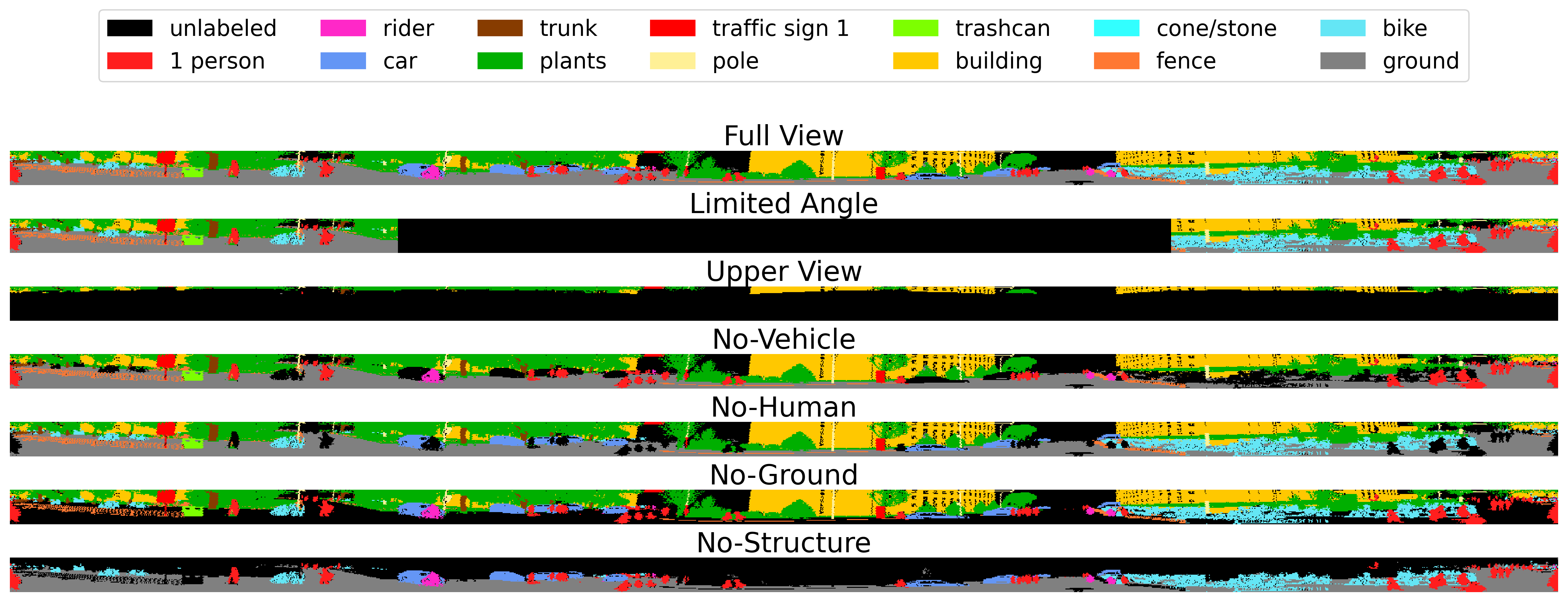}
        \caption{Heterogeneous LiDAR Projections}
        \label{fig:heterogeneity_visulatizaitons}
    \end{subfigure}
    \hfill
    \begin{subfigure}[b]{0.48\textwidth}
        \centering
        \includegraphics[width=1.1\linewidth]{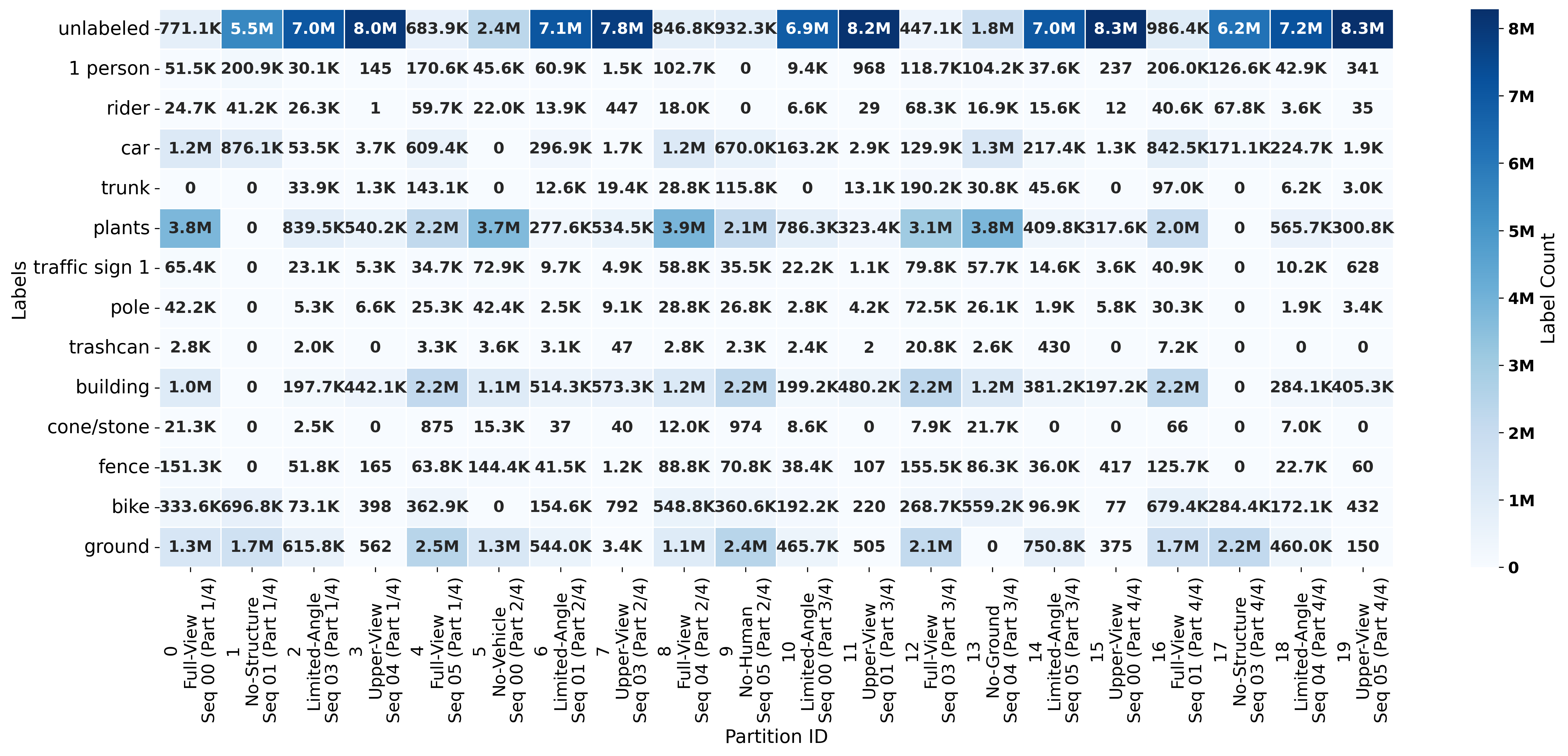}
        \caption{Label Distribution across Client Datasets}
        \label{fig:client_split_distribution}
    \end{subfigure}%
    \caption{Overview of client data heterogeneity in the FL simulated environment. \textbf{(a)} Heterogeneous LiDAR 2D projection frames mapping the $360^\circ$ panoramic environment, produced by each client’ specific observational filter (e.g., full view, restricted view, or blind spots). \textbf{(b)} The total physical points per label aggregated over all route frames in each client's dataset, highlighting the inherent class imbalance caused by each client capturing a different part of the car route and applying specific observational filters. }
    \label{fig:client_data_heterogeneity}
\end{figure*}

\subsection{Experimental Setup}
\label{exp_setup}

We evaluate the effectiveness of the proposed defense strategies against the considered attack scenarios in a heterogeneous autonomous-driving setting using the SemanticPOSS dataset. To this end, we simulate an FL system using the Flower framework, comprising a central server and $20$ participating vehicles (acting as FL clients) engaged in the collaborative training of a LiDAR semantic segmentation model on distributed point-cloud data. Each vehicle is allocated a distinct segment of a driving route from the SemanticPOSS dataset to serve as its local dataset. To model the observational variability encountered in physical autonomous-driving deployments, we impose heterogeneous sensor-level constraints on each vehicle's local dataset. In particular, the point-cloud frames are filtered through different observational configurations, including full-view observations, restricted-view perspectives (e.g., limited angular fields or elevated views), and blind-spot scenarios characterized by the omission of specific semantic classes (e.g., vehicles, pedestrians, ground surfaces, or structural elements).

We evaluate the resilience of the proposed defenses against adversarial attacks targeting the FL training process, with the objective of degrading global model accuracy. Specifically, we assume a highly adversarial Byzantine setting in which $50\%$ of the participating vehicles exhibit malicious behavior. The federated training procedure is conducted for $30$ communication rounds, with each participating vehicle performing $3$ local epochs per round before transmitting its local updates to the central server. Local optimization is performed using the Adam optimizer with a learning rate of $2 \times 10^{-3}$ and a weight decay coefficient of $5 \times 10^{-4}$. All experiments are executed on a server equipped with $40$ CPU cores, $168$ GB of system memory, and an NVIDIA L40S GPU with $48$ GB of dedicated VRAM.

Centralized accuracy serves as the primary evaluation metric across all defense-attack scenarios. Specifically, this metric is computed using a server-side evaluation test set defined by the SemanticPOSS dataset, as described below. In each experimental trial, both the defense mechanism and the adversarial attacks are initiated at the first communication round and persist throughout the entire simulation. To rigorously assess the effectiveness of each defense strategy, we compute the maximum centralized accuracy over all communication rounds, as detailed in the experimental results. To support reproducibility, the implementation used in our experiments is available in our public codebase\footnote{The codebase is available at: \url{https://github.com/Krith-man/AutoSegFL}}.

The reminder of the experimental setup describes in further detail the SemanticPOSS dataset, the semantic segmentation model employed, and the heterogeneous data partitioning strategy used to distribute the training data across the FL participants.

\subsubsection{\textbf{Dataset}}

SemanticPOSS \cite{pan2020semanticposspointclouddataset} is a LiDAR point-cloud dataset designed for semantic segmentation in autonomous-driving scenarios. It contains $2,988$ diverse and complicated LiDAR scans with point-wise semantic annotations across $14$ classes, including a large number of dynamic instances. Structurally, these LiDAR scans are organized into six distinct temporal sequences, of which five are allocated for the training phase, while the remaining sequence serves as the evaluation set for the global model at the FL server. 

The dataset facilitates its integration into existing LiDAR semantic segmentation pipelines. A large number of dynamic objects is one of the main characteristics that distinguishes SemanticPOSS from other existing 3D point-cloud datasets. In autonomous-driving scenarios, the accurate recognition and segmentation of dynamic objects, such as pedestrians and vehicles, is crucial for safe perception and decision-making. Therefore, the complex and dynamic scenes included in SemanticPOSS can support the development and evaluation of more robust autonomous-driving systems across diverse environments.


\subsubsection{\textbf{Model}}

For the model architecture, a ResNet-34-based model for 3D LiDAR semantic segmentation is employed. This architecture processes 2D representations derived from the 3D point clouds, capturing the full $360^\circ$ panoramic view of the environment.  Specifically, the model is trained using a rich set of geometric characteristics mapped into 2D image spaces, which give the model information about how far away objects are, their exact location in 3D space, and the physical shape or volume of the space around them. By extracting those complex spatial features from the 2D dense representations, the primary objective is to perform precise point-wise classification, enabling the model to accurately predict a specific semantic category, such as \textit{bike} or \textit{person} for every individual point within the environment.

During the local training phase of the FL process, each client trains the global model using its own local dataset, which consists of a unique subset of the routes provided by the SemanticPOSS dataset. As the model iterates through this distinct data in batches, it utilizes the aforementioned geometric input characteristics alongside the true 2D projected labels to generate predictions. The model's weights are then updated by calculating the error through a sophisticated, multi-part loss strategy. A multi-part approach is essential for complex semantic segmentation tasks because a single metric cannot simultaneously optimize point-wise accuracy, and spatial delineation. Therefore, our model uses a three-part loss strategy where each component targets a specific aspect of the image:
\begin{itemize}
    \item \textit{Negative Log-Likelihood Loss}: Handles the baseline pixel classification and ensures that underrepresented objects are weighted appropriately.
    \item \textit{Lovász-Softmax Loss} \cite{berman2018lovasz}: Evaluates objects as a whole rather than pixel-by-pixel, directly optimizing the Jaccard index, between the prediction and the ground truth to ensure accurate object shapes.
    \item \textit{Boundary Loss} \cite{bokhovkin2019boundary}: Focuses specifically on improving the model's ability to predict sharp and accurate boundaries between different classes.
\end{itemize}

To stabilize training, the model also uses the technique of Deep Supervision \cite{lee2015deeply}. The combined loss is evaluated at multiple internal resolution levels, namely at resolutions downsampled by factors of two, four, and eight relative to the original scale. Incorporating these intermediate calculations forces the earlier layers of the network to learn stronger features, speeding up training and improving overall robustness.

\subsubsection{\textbf{Heterogeneous Data Partitioning}}

To establish a non-IID FL scenario, the local training data for each participant is partitioned across two distinct dimensions. First, spatial distribution is achieved by allocating unique segments of the SemanticPOSS training driving routes to different participants. Second, to simulate heterogeneous sensing capabilities, a distinct observational filter is applied to each participant's local dataset. As illustrated in Figure~$\ref{fig:heterogeneity_visulatizaitons}$, we propose four fundamental types of observational filters:

\begin{itemize}
    \item \textit{Full View}: The baseline configuration, wherein the complete 2D image representation of the 3D point cloud is preserved without any loss of information.
    \item \textit{Limited Angle}: This setting restricts the sensor's Field of View (FOV), allowing it to capture only a specific slice of the surrounding environment. Because we set the FOV to $90^\circ$, the client only ``sees'' a quarter of its surroundings. Any data outside of this $90^\circ$ section is essentially hidden and reassigned to the \textit{unlabeled} class, instead of using the normal $360^\circ$ view.
    \item \textit{Upper View}: A height-based filter that keeps only the data points above a set vertical threshold ($Z=1.5$). Because everything below this cutoff is dropped, it acts like a tilted sensor, under which objects such as \textit{ground} or \textit{bike} are masked out and reassigned to the \textit{unlabeled} class.
    \item \textit{Blind Class}: A semantic filter designed to restrict the training data by excluding a predefined subset of classes.
\end{itemize}

To systematically implement the \textit{Blind Class} filter, the 14 base semantic classes provided by the SemanticPOSS dataset are aggregated into four overarching semantic macro-categories: \textit{Vehicle} (car, bike), \textit{Human} (person, rider), \textit{Ground} (ground), and \textit{Structure} (trunk, traffic sign, trashcan, cone/stone, plants, pole, building, and fence). As depicted in Figure~$\ref{fig:heterogeneity_visulatizaitons}$, each \textit{Blind-Class} configuration excludes the respective semantic categories from the 2D image representation by converting their labels to \textit{unlabeled}. 

Consequently, Figure~$\ref{fig:client_split_distribution}$ presents a heatmap detailing the total number of physical points among all frames per semantic label for each FL participant. The x-axis indicates the specific segment of the SemanticPOSS training route assigned to each respective FL participant, alongside the corresponding observational filter applied to that route. The integration of these observational filters facilitates a highly heterogeneous data partitioning strategy across clients within the automotive dataset, ensuring that each participants processes a distinct spatial route subject to a unique sensory configuration.

\begin{table*}[t]
\caption{Centralized accuracy performance of defense mechanisms across six adversarial scenarios. The reported values reflect the maximum accuracy achieved over 30 communication rounds in a simulated FL environment, utilizing 20 data-heterogeneous participants derived from the SemanticPOSS dataset. Boldface indicates the best-performing method for each attack scenario.}
\centering
\scriptsize
\setlength{\tabcolsep}{16pt}
\renewcommand{\arraystretch}{1.25}
\begin{tabular}{lcccccc}
\toprule
& \multicolumn{6}{c}{\textbf{Attack Type}} \\
\textbf{Defense Method} & \textbf{No Attack} & \textbf{Semantic Label-Flip} & \textbf{Sign-Flip} & \textbf{Gaussian} & \textbf{IPM} & \textbf{ALIE} \\
\midrule

FedGreed              & \textbf{70.9} & \textbf{68.27} & \textbf{66.82} & \textbf{68.40} & \textbf{65.71} & \textbf{69.25}  \\
Loss-based Clustering & 66.84 & 64.63 & 47.40 & 65.68 & 60.31 & 68.58 \\
Mean                  & 68.00 & 27.60 & 43.95 & 40.33 & 58.96 & 40.32  \\
Multi-Krum            & 67.81 & 67.05 & 58.11 & 40.07 & 40.33 & 40.3 \\
RFA                   & 69.95 & 62.89 & 45.95 & 42.59 & 39.67 & 56.08 \\
FL-Defender           & 68.26 & 49.47 & 51.41 & 38.37 & 5.50 & 39.63 \\
FoolsGold             & 63.92 & 25.15 & 62.59 & 40.29 & 45.21 & 38.74 \\

\bottomrule
\end{tabular}
\label{tab:defense_vs_attack}
\end{table*}

\subsection{Experimental Results}
\label{exp_results}

Table~\ref{tab:defense_vs_attack} reports the maximum centralized accuracy achieved by the evaluated defense mechanisms across all attack scenarios in a heterogeneous FL system comprising $20$ vehicles over $30$ communication rounds. Under this systematic comparison, it is clearly visible that FedGreed and Loss-based Clustering consistently outperform the alternative defense methods, with FedGreed demonstrating the highest robustness across all evaluated threat models. As discussed in Section~\ref{defences}, both of these defense mechanisms leverage a small server-side validation set, which in our experiments is configured to equal $10\%$ of the total evaluation test set.


FedGreed emerged as the most robust defense mechanism, consistently achieving centralized accuracies close to the baseline 'No Attack' scenario ($70.9\%$). Specifically, FedGreed maintained high robustness against basic attacks, such as Label-Flip ($68.27\%$), Sign-Flip ($66.82\%$), and Gaussian noise ($68.40\%$), as well as sophisticated attacks like IPM ($65.71\%$) and ALIE ($69.25\%$). This strong resilience is rooted in the behavior of the client loss values evaluated on the server-side validation set. Under basic, high-magnitude attacks (e.g., Sign-Flip and Gaussian noise), the loss values of malicious and honest clients are distinct due to the disruptive nature of the perturbations, making detection straightforward. Conversely, under sophisticated optimization attacks like ALIE and IPM, malicious updates are carefully crafted to remain within a statistically plausible range alongside honest updates, keeping their corresponding loss values extremely close. Despite this narrow margin, FedGreed successfully differentiates these contributions because the honest clients' updates still yield marginally lower validation losses than the most well-disguised malicious updates. This statistical margin enables the greedy selection algorithm to initialize and incrementally expand the client aggregation set. By sorting candidates by ascending validation loss, the algorithm evaluates and appends each client update only if the resulting joint subset yields a strictly lower validation loss than the previous configuration.

Similarly, Loss-based Clustering proved to be the second most effective defense, successfully separating honest and malicious clients in almost all threat scenarios. However, compared to FedGreed, its Loss-based separation is less precise. Because the boundaries between honest and well-crafted malicious loss values are narrow, a small number of malicious updates are occasionally misclustered alongside honest ones, resulting in a slightly lower maximum centralized accuracy. This boundary-separation vulnerability culminated in a failure under the basic Sign-Flip attack, where accuracy dropped to $47.40\%$. In this instance, a set of the least malicious clients were misclassified as honest during the K-Means clustering step, as its validation loss was closer to the honest centroid than to the malicious one. Once this malicious update was incorporated into the honest cluster, the global model was severely compromised, and the defense was unable to recover.

Regarding the alternative defense strategies, the baseline Mean aggregator performs poorly under all adversarial conditions due to its complete lack of anomaly filtering. In contrast, Multi-Krum successfully mitigates attacks such as Sign-Flip ($58.11\%$) and Semantic Label-Flip ($67.05\%$). Because its core selection process filters updates based on Euclidean distance, it easily discards perturbations due to inverted model updates or data poisoning. However, Multi-Krum suffers severe degradation under ALIE ($40.3\%$), and IPM ($40.33\%$) attacks. Because these sophisticated adversaries craft malicious updates that remain tightly grouped within the mathematical distance threshold of benign updates, they manange to confuse Multi-Krum's distance-based selection.

FoolsGold's defense relies on detecting correlated, historical directional alignments among colluding clients. Thus, while it mitigates basic Sign-Flip attack, it fails against scenarios with high angular diversity. For example, IPM ($45.21\%$) and ALIE ($38.74\%$) attacks mask their updates within natural client heterogeneity to evade angular detection over time. RFA degrades under adversarial conditions, showing high vulnerability to IPM ($39.67\%$), Gaussian ($42.59\%$), and Sign-Flip ($45.95\%$), and only sufficient resilience against Label-Flip ($62.89\%$) and ALIE ($56.08\%$). Coordinate attacks such as IPM, exploit RFA by shifting the robust center point to its own advantage. RFA thinks the malicious updates are the ``normal'' ones, entirely silencing the honest updates and directly incorporating the poison into the global model. Similarly, FL-Defender shows moderate resilience to most attacks, but its performance drops sharply under the IPM ($5.50\%$) attack. In this case, malicious updates form a dominant group that hijacks the defense's similarity centroid calculation, causing the algorithm to assign high trust to the attackers while discarding honest clients as anomalies.

\section{Conclusion}
\label{conclusion}

In this work, we evaluated our previously proposed defense mechanisms, FedGreed and Loss-based Clustering, alongside state-of-the-art aggregation mechanisms and more advanced defence approaches in an automotive semantic segmentation task. The primary objective was to enable secure collaboration among participating vehicles to enhance semantic scene understanding. To replicate realistic autonomous driving conditions, we partitioned routes from the SemanticPOSS dataset among vehicles and modeled sensor heterogeneity via client-specific observational filters on 3D LiDAR frames. Our experimental results demonstrated that FedGreed is the most robust defense among all evaluated candidates, consistently maintaining high accuracy across various adversarial attack scenarios. Future work will focus on expanding these methods to real-time autonomous systems and exploring their generalizability to other domains, such as time-series forecast.

\section*{Acknowledgment}
This paper has received funding from the European Union’s Horizon Europe research and innovation actions under grant agreement No 101168560 (CoEvolution). Views and opinions expressed are however those of the author(s) only and do not necessarily reflect those of the European Union or the Commission. Neither the European Union nor the granting authority can be held responsible for them.

\bibliographystyle{IEEEtran}
\bibliography{references}

\end{document}